\ifdefined\XeTeXversion
  \DeclareFontFamily{TU}{ptm}{}
  \DeclareFontShape{TU}{ptm}{m}{n}{<-> "[texgyretermes-regular.otf]:mapping=tex-text;"}{}
  \DeclareFontShape{TU}{ptm}{m}{it}{<-> "[texgyretermes-italic.otf]:mapping=tex-text;"}{}
  \DeclareFontShape{TU}{ptm}{bx}{n}{<-> "[texgyretermes-bold.otf]:mapping=tex-text;"}{}
  \DeclareFontShape{TU}{ptm}{bx}{it}{<-> "[texgyretermes-bolditalic.otf]:mapping=tex-text;"}{}
\fi
\documentclass[10pt,journal,letterpaper]{IEEEtran}
\usepackage{fontspec}
\usepackage{amsmath,amssymb,amsfonts,graphicx,booktabs,array,url,cite}
\usepackage{tikz}
\usetikzlibrary{arrows.meta}
\newfontfamily\figsans{texgyreheros}[Extension=.otf,UprightFont=*-regular,BoldFont=*-bold]
\usepackage[hidelinks]{hyperref}
\makeatletter
\newcommand{\TableCaptionType}{\def\@captype{table}}
\makeatother
\AtBeginDocument{\setlength{\abovedisplayskip}{5pt plus 1.5pt minus 1.5pt}\setlength{\belowdisplayskip}{5pt plus 1.5pt minus 1.5pt}}
\hypersetup{pdfauthor={Yang Liu, Ran Yang, Liuzhao Li, and Xiang Gao},pdftitle={Lightning-GS: Geometry-Guided LiDAR–Camera 3D Gaussian Splatting for Novel View Synthesis}}

\begin{document}

\title{Lightning-GS: Geometry-Guided LiDAR--Camera\\3D Gaussian Splatting for Novel View Synthesis}

\author{Yang~Liu\textsuperscript{\ensuremath{\dagger}},
        Ran~Yang\textsuperscript{\ensuremath{\dagger}},
        Liuzhao~Li, and Xiang~Gao\textsuperscript{\ensuremath{\ast}}%
\thanks{\textsuperscript{\ensuremath{\dagger}}Yang Liu and Ran Yang contributed equally as co-first authors.}%
\thanks{Yang Liu, Liuzhao Li, and Xiang Gao are with Genisom AI, Beijing, China.}%
\thanks{Ran Yang is with the Chinese Academy of Surveying and Mapping, Beijing, China.}%
\thanks{\textsuperscript{\ensuremath{\ast}}\textit{Corresponding author: Xiang Gao} (e-mail: \href{mailto:gao.xiang.thu@gmail.com}{gao.xiang.thu@gmail.com}).}}

\markboth{}{}

\maketitle

\begin{abstract}
3D Gaussian splatting (3DGS) enables photorealistic scene reconstruction and real-time rendering of novel views. Conventional 3DGS pipelines typically rely on computationally expensive structure from motion to estimate camera poses and initialize scene geometry. LiDAR--camera systems, however, can directly leverage existing trajectories and point clouds for initialization. Even with accurate initialization, photometric optimization can move Gaussians away from measured surfaces to compensate for errors in supervision or sensor alignment. To address this problem, we introduce Lightning-GS, an offline 3DGS framework that uses LiDAR geometry throughout reconstruction. First, we adapt Gaussian sampling to local surface geometry and impose direction-dependent bounds on center displacement. Second, the framework projects the map into training views to correct semantic masks and exclude occluded points from depth supervision. Third, spatiotemporal self-calibration accounts for shared extrinsic and timing errors as well as frame-specific trajectory errors. Extensive experiments on public datasets and real-world data collected across diverse platforms demonstrate that Lightning-GS achieves higher-quality novel-view synthesis with improved surface coverage and geometric consistency.
\end{abstract}


\section{Introduction}

Photorealistic and metrically accurate 3D maps are a fundamental requirement for many robotic applications, including inspection, simulation, and teleoperation. Among existing representations for such maps, 3D Gaussian splatting (3DGS)~\cite{ref1} has become particularly popular because it renders photorealistic novel views in real time. Conventional 3DGS pipelines, however, rely on structure from motion (SfM) to estimate camera poses and sparse geometry, incurring substantial computational overhead in large-scale scenes. LiDAR--camera systems provide an efficient alternative by reusing existing metric point clouds and trajectories~\cite{ref2,ref3,ref4,ref5,ref6,ref7}, whether from simultaneous localization and mapping (SLAM) or surveying scanners. Yet LiDAR sampling density varies sharply with range and incidence angle, leaving coverage gaps under per-point or coarse voxel-based initialization. Although photometric optimization can fill these gaps, unconstrained updates or soft geometric penalties allow Gaussian centers to drift off measured surfaces~\cite{ref60}, degrading geometric consistency.

Beyond geometric representation, reconstruction quality also depends on the reliability of photometric and depth supervision. Projecting sparse LiDAR points directly into camera views without surface-level occlusion handling can leak background depths through foreground gaps. Meanwhile, LiDAR--camera pipelines increasingly rely on semantic masks to exclude sky and moving objects~\cite{ref6,ref7,ref13}. Errors in these masks can exclude valid observations from training or cause the model to treat occupied regions as empty.

\begin{figure*}[!t]
\centering
\resizebox{\linewidth}{!}{%
% Figure 1. Coordinates are in points, measured from the upper left.
\begingroup%
\definecolor{fgInk}{HTML}{172E42}%
\definecolor{fgSub}{HTML}{40576B}%
\definecolor{fgRule}{HTML}{C6D4DF}%
\definecolor{fgBlue}{HTML}{1B548F}%
\definecolor{fgTeal}{HTML}{006A60}%
\definecolor{fgGold}{HTML}{984A0E}%
\definecolor{fgIce}{HTML}{EAF2FA}%
\definecolor{fgMint}{HTML}{E4F4F0}%
\definecolor{fgSand}{HTML}{FCF0E2}%
\definecolor{fgGray}{HTML}{EFF3F6}%
\newcommand{\ftext}[4]{\node[#3] at (#1,#2) {#4};}%
% Center (x,y), width, original panel left/top/right/bottom (pixels).
\newcommand{\fpanel}[7]{%
 \pgfmathsetmacro{\fw}{1633/(#6-#4)*#3}%
 \pgfmathsetmacro{\fh}{#3*(#7-#5)/(#6-#4)}%
 \pgfmathsetmacro{\fx}{#1-#3/2-#4/(#6-#4)*#3}%
 \pgfmathsetmacro{\fy}{#2-\fh/2-#5/(#6-#4)*#3}%
 \begin{scope}%
 \clip[rounded corners=1.3pt] ({#1-#3/2},{#2-\fh/2}) rectangle ({#1+#3/2},{#2+\fh/2});
 \node[anchor=north west] at (\fx,\fy) {\includegraphics[width=\fw pt]{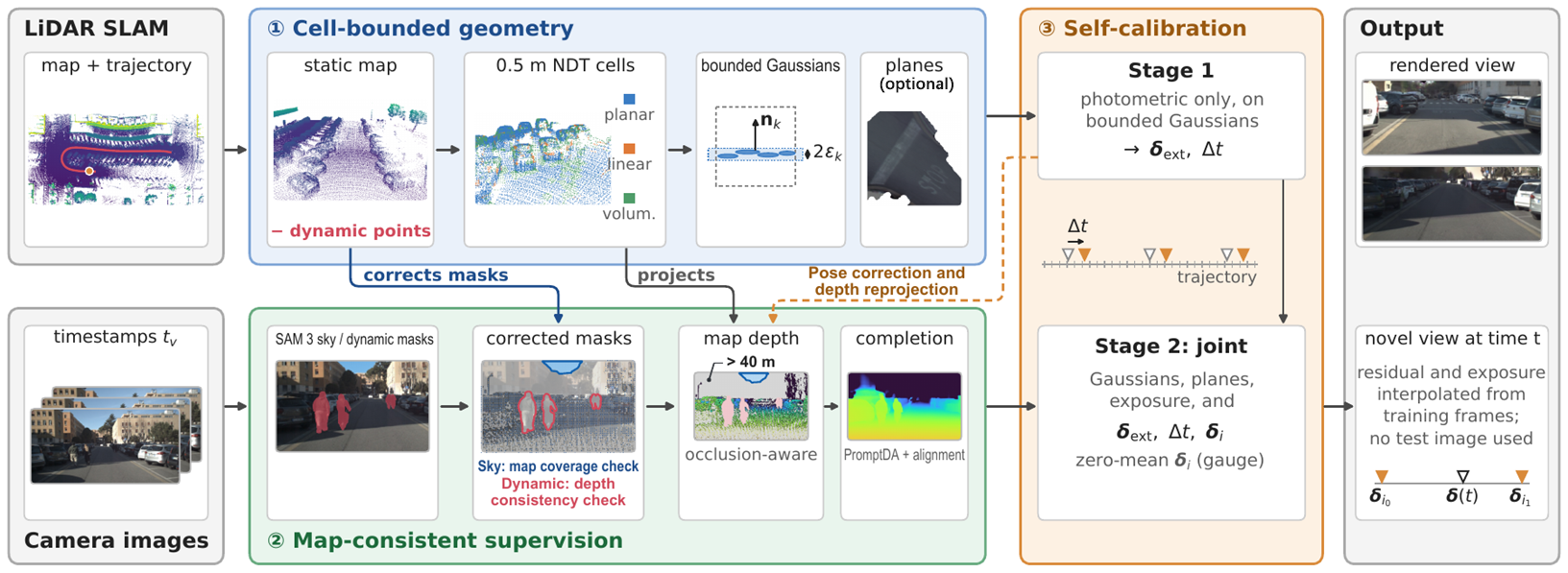}};
 \end{scope}}%
\begin{tikzpicture}[x=1pt,y=-1pt,
 every node/.style={inner sep=0pt,outer sep=0pt,text=fgInk,font=\figsans\fontsize{7.25}{8.6}\selectfont,align=center},
 head/.style={font=\figsans\bfseries\fontsize{8.7}{9.5}\selectfont},
 title/.style={font=\figsans\bfseries\fontsize{7.6}{8.5}\selectfont},
 sub/.style={font=\figsans\fontsize{6.95}{8.4}\selectfont,text=fgSub},
 flow/.style={line width=.8pt,draw=fgSub,-{Stealth[length=3.6pt,width=3.7pt]}},
 card/.style={rounded corners=2.4pt,fill=white,draw=fgRule,line width=.45pt},
 band/.style={rounded corners=3pt,line width=.55pt}]
\path[use as bounding box] (0,0) rectangle (516,200);
\begin{scope}[overlay]
% Module boundaries
\path[band,draw=fgRule,fill=fgGray] (.4,.4) rectangle (65,199.6);
\path[band,draw=fgBlue!54,fill=fgIce] (76,.4) rectangle (312,87);
\path[band,draw=fgTeal!54,fill=fgMint] (76,113) rectangle (312,199.6);
\path[band,draw=fgGold!55,fill=fgSand] (323,.4) rectangle (431,199.6);
\path[band,draw=fgRule,fill=fgGray] (442,.4) rectangle (515.6,199.6);
\ftext{32.5}{10}{head}{Inputs}
\ftext{194}{10}{head,text=fgBlue}{1\quad Cell-bounded Gaussians}
\ftext{194}{190}{head,text=fgTeal}{2\quad Map-consistent supervision}
\ftext{377}{10}{head,text=fgGold}{3\quad Self-calibration}
\ftext{479}{10}{head}{Novel views}
\foreach \x in {113,194,275}{
 \path[card] (\x-32.5,19) rectangle (\x+32.5,82.5);
 \path[card] (\x-32.5,117.5) rectangle (\x+32.5,181);}
\foreach \y in {51,149}{
 \foreach \x/\xx in {65/76,146/161,227/242,312/323}
 \draw[flow] (\x,\y)--(\xx,\y);}
\draw[flow] (431,149)--(442,149);
% Input stream
\ftext{32.5}{28}{title}{LiDAR map}
\fpanel{32.5}{51}{58}{29}{118}{213}{215}
\ftext{32.5}{75}{sub}{Nominal poses}
\draw[fgRule] (6,100)--(59,100);
\ftext{32.5}{126}{title}{RGB images}
\fpanel{32.5}{149}{57}{31}{401}{211}{505}
\ftext{32.5}{173}{sub}{Timestamps $t_v$}
% Cell geometry
\ftext{113}{28}{title}{Static map}
\fpanel{113}{51}{53}{284}{108}{446}{210}
\ftext{113}{75}{sub}{Remove transients}
\ftext{194}{28}{title}{NDT cells}
\fpanel{194}{51}{49}{496}{119}{629}{213}
\ftext{194}{75}{sub}{Cell size 0.5 m}
\ftext{275}{28}{title}{Gaussians}
\draw[densely dashed,fgSub!70,line width=.55pt] (254,36) rectangle (293,68);
\fill[fgBlue!14] (250,54) rectangle (297,61);
\foreach \y in {54,61}{\draw[fgBlue!80,line width=.48pt] (250,\y)--(297,\y);}
\foreach \x/\y in {258/58.3,273/56.3,288/58}{\fill[fgBlue!82] (\x,\y) ellipse (6.8pt and 1.9pt);}
\draw[flow,draw=fgInk] (273,54)--(273,39);
\ftext{282}{42}{sub}{$\mathbf n_k$}
\draw[fgBlue,line width=.65pt] (298,54)--(298,61) (296,54)--(300,54) (296,61)--(300,61);
\ftext{298}{49}{sub,text=fgBlue}{$2\epsilon_k$}
\ftext{275}{75}{sub}{Bounded centers}
% Cross-stream links. The map and depth targets share column axes.
\draw[flow,draw=fgBlue] (113,83)--(113,117);
\ftext{107.5}{100}{sub,text=fgBlue,anchor=east}{Mask check}
\draw[flow,draw=fgBlue] (194,83)--(194,117);
\ftext{188.5}{100}{sub,text=fgBlue,anchor=east}{Projection}
\draw[flow,draw=fgGold,dash pattern=on 3pt off 1.7pt] (377,100)--(194.5,100);
\ftext{262}{94}{sub,text=fgGold}{Reproject depth at updated poses}
% Supervision
\ftext{113}{126}{title}{Mask correction}
\fpanel{113}{149}{56}{501}{376}{661}{471}
\ftext{113}{173}{sub}{SAM 3 masks}
\ftext{194}{126}{title}{Map depth}
\fpanel{194}{149}{56}{725}{391}{840}{457}
\ftext{194}{173}{sub}{Occlusion test}
\ftext{275}{126}{title}{Completion}
\fpanel{275}{149}{56}{884}{390}{999}{456}
\ftext{275}{173}{sub}{Aligned PromptDA}
% Joint estimation
\path[card] (328,19) rectangle (426,82.5);
\path[card] (328,117.5) rectangle (426,181);
\ftext{377}{29}{title,text=fgGold}{Stage 1}
\ftext{377}{41}{title}{Global calibration}
\ftext{377}{57}{sub}{Photometric loss on\\bounded Gaussians}
\ftext{377}{74}{}{$\boldsymbol{\delta}_{\rm ext},\ \Delta t$}
\draw[flow,draw=fgGold] (377,83)--(377,117);

\fill[fgGold] (377,100) circle (1.7pt);
\ftext{377}{128}{title,text=fgGold}{Stage 2}
\ftext{377}{140}{title}{Joint optimization}
\ftext{377}{154}{sub}{Gaussians, planes (opt.),\\exposure and poses}
\ftext{377}{172}{}{$\boldsymbol{\delta}_{\rm ext},\ \Delta t,\ \boldsymbol{\delta}_i\ (\bar{\boldsymbol{\delta}}=0)$}
% Novel-view rendering
\fpanel{479}{39}{64}{1420}{84}{1605}{161}
\fpanel{479}{70}{64}{1420}{174}{1605}{251}
\draw[flow] (479,112)--(479,89);
\ftext{479}{123}{title}{Interpolation}
\ftext{479}{139}{sub}{Pose residuals and\\exposure at $t$}
\draw[fgSub,line width=.65pt] (450,159)--(508,159);
\foreach \x in {453,505}{\fill[fgGold] (\x,159) circle (2.1pt);}
\draw[fgInk,line width=.8pt,fill=white] (479,159) circle (2.1pt);
\ftext{453}{168}{sub}{$t_{i_0}$}
\ftext{479}{168}{sub}{$t$}
\ftext{505}{168}{sub}{$t_{i_1}$}
\ftext{479}{185}{sub}{Training views only}
\end{scope}
\end{tikzpicture}%
\endgroup%
}
\caption{\textbf{Overview of the Lightning-GS framework.} Given timestamped images, nominal camera poses, and a metric LiDAR map (from SLAM or an external source), the static map serves as a unified geometric reference across cell-bounded Gaussians, map-consistent supervision, and spatiotemporal self-calibration. Visual examples are from VBR~\cite{ref8}, where gray areas denote LiDAR-blind static regions supervised by depth completion.}
\end{figure*}

Even with reliable supervision, spatial and temporal misalignment across sensors can severely degrade reconstruction fidelity. On practical platforms, residual extrinsic errors, clock offsets, and trajectory drift can misalign images with the LiDAR map by several pixels. Photometric optimization then shifts, stretches, or duplicates Gaussians to fit training views at the expense of novel-view quality. Existing calibration methods typically treat input trajectories as fixed~\cite{ref10,ref11,ref12}, leaving trajectory drift unmodeled. Conversely, per-frame pose refinement during reconstruction creates train--test pose mismatches at novel viewpoints~\cite{ref39,ref40}. Jointly addressing sensor miscalibration and trajectory drift while preserving pose consistency at unseen views remains challenging.

Our key insight is that the measured LiDAR map can serve as a unified geometric reference throughout 3DGS reconstruction, guiding primitive representation, supervision verification, and sensor alignment. Based on this insight, we introduce Lightning-GS, an offline LiDAR--camera 3DGS framework that reuses metric point clouds and timestamped trajectories without SfM. Our main contributions are summarized as follows:

\begin{itemize}
\item \textbf{Cell-bounded Gaussians (Section~III-A).} The LiDAR map guides Gaussian initialization and imposes hard bounds on center displacement throughout training. Gaussians are sampled from class-specific templates in frozen normal distributions transform (NDT) cells, while bounded local reparameterization allows tangential motion and strictly limits normal displacement.

\item \textbf{Map-consistent supervision (Section~III-B).} We project the static map into training views to build occlusion-aware depth targets and check semantic masks against measured geometry, overturning false sky and dynamic labels to restore valid static supervision.

\item \textbf{Spatiotemporal self-calibration (Section~III-C).} We formulate a two-stage, gauge-constrained pose-error model that separates shared extrinsic errors and a global time offset from zero-mean per-frame residuals. Temporal interpolation transfers these corrections to novel views without using test images.
\end{itemize}

Across four public datasets and six self-collected sequences, Lightning-GS achieves the highest PSNR and SSIM and the lowest LPIPS among the ranked offline methods on each sequence. It also improves surface coverage on Oxford Spires.

\section{Related Work}

\textbf{LiDAR-assisted Gaussian splatting.} Metric LiDAR data provide reliable geometry for 3DGS where visual feature matching degrades. Online systems such as Gaussian-LIC~\cite{ref3} and GS-LIVO~\cite{ref5} build Gaussian maps alongside odometry, while Gaussian-LIC2~\cite{ref4} and LVI-GS~\cite{ref58} add depth supervision and multiscale training. Offline methods exploit the full accumulated map: LetsGo~\cite{ref6} applies depth priors to suppress floaters, whereas LI-GS~\cite{ref7} and GS-SDF~\cite{ref17} guide reconstruction with Gaussian mixtures and neural signed distance fields. Lightning-GS uses the LiDAR map as a common geometric reference for Gaussian initialization, constrained optimization, supervision, and sensor alignment.

\textbf{Gaussian initialization and geometric constraints.} Per-point initialization leaves gaps where LiDAR returns are sparse. LIV-GaussMap~\cite{ref2} and GS-LIVM~\cite{ref14} use local covariance to adapt Gaussian shape. Tak~\emph{et al.}~\cite{ref62} share covariance estimates between tracking and mapping. These priors guide initialization but cannot prevent subsequent drift~\cite{ref60}. Image-based methods regularize geometry with surface discs~\cite{ref27} or learned anchors~\cite{ref25}. LiDAR-assisted methods use distance fields~\cite{ref17} or probabilistic scaffolds~\cite{ref7,ref19}. Strong photometric gradients can overcome soft penalties, whereas fixing centers at LiDAR points~\cite{ref12} prevents local adjustment. Textured primitives and meshes~\cite{ref30,ref32} reduce redundancy on planar surfaces. Lightning-GS samples Gaussians by NDT cell class and bounds their motion in the local eigenframe.

\textbf{Photometric and depth supervision.} LiDAR-assisted 3DGS uses projected scans for depth supervision~\cite{ref4,ref6,ref7,ref13} and depth completion in blind regions~\cite{ref4}. Without occlusion filtering, background points can project onto foreground edges. Outdoor systems use semantic masks~\cite{ref13}, motion models~\cite{ref21}, photometric filtering~\cite{ref22}, multi-view reliability propagation~\cite{ref61}, or ray casting~\cite{ref23} to exclude unreliable observations. These filters can also discard valid measurements of static surfaces. Lightning-GS checks sky and dynamic masks against the static map and uses visibility tests to reject occluded depth samples.

\textbf{Spatiotemporal calibration and pose optimization.} Extrinsic errors, clock offsets, and trajectory drift misalign images and geometry. Calibration methods use targets~\cite{ref63}, neural fields~\cite{ref10,ref11}, or Gaussian splatting~\cite{ref12,ref59}. Methods that assume a fixed trajectory cannot correct frame-specific drift. Joint pose optimization~\cite{ref35,ref39,ref40} raises a separate problem for novel views. NeuRAD~\cite{ref40} disables pose refinement at evaluation, while Peng~\emph{et al.}~\cite{ref39} fit poses to test images without estimating timing offsets. Lightning-GS estimates shared calibration parameters and interpolates pose residuals at novel timestamps without test images.

\section{Method}

\textbf{Framework overview.} Lightning-GS takes timestamped images with camera intrinsics, nominal poses, and a metric LiDAR map as input (Fig.~1). External maps and trajectories can directly replace the SLAM front end; per-frame scans, when available, further enable transient-point filtering and dynamic-mask verification. Training runs in two stages: Stage~1 estimates shared calibration corrections using a temporary bounded model, and Stage~2 rebuilds depth targets and Gaussian initialization before jointly optimizing appearance, global calibration, and per-frame trajectory residuals.

\subsection{Cell-Bounded Gaussians}

When photometric and geometric objectives conflict, soft penalties cannot guarantee that Gaussians stay near measured surfaces. We therefore anchor each map-initialized Gaussian to its parent NDT cell with hard directional bounds that allow tangential freedom while strictly limiting normal displacement.

\textbf{Gaussian initialization from NDT cells.} We partition the static map into NDT cells~\cite{ref42} of side $s = 0.5\text{ m}$. Each cell $k$ holds a point set $\mathcal{P}_k$ with mean $\boldsymbol{\mu}_k$ and covariance $\Sigma_k = R_k \operatorname{diag}(\sigma_1^2, \sigma_2^2, \sigma_3^2) R_k^\top$ ($\sigma_1 \ge \sigma_2 \ge \sigma_3$). Using linearity $a_{1\mathrm{D}} = (\sigma_1 - \sigma_2)/\sigma_1$ and planarity $a_{2\mathrm{D}} = (\sigma_2 - \sigma_3)/\sigma_1$~\cite{ref43}, we classify each cell as planar, linear, or volumetric. The eigenframe $R_k = [\mathbf{t}_1, \mathbf{t}_2, \mathbf{n}_k]$ and cell statistics are then frozen throughout training.

Each class uses a tailored template. Planar convex hulls are rendered into all training views with a hard z-buffer to resolve occlusion. Each patch is sampled in its largest, most frontal view on a gradient-adaptive lattice and back-projected as surface discs aligned with $\mathbf{n}_k$. Linear cells receive Gaussians elongated along $\mathbf{t}_1$ at map points, and volumetric cells receive isotropic ones, colored from the nearest unoccluded view.

\textbf{Bounded reparameterization and densification.} Every map-initialized Gaussian $g$ keeps its parent cell $k = \pi(g)$ throughout training. Its center $\mathbf{x}_g$ and orientation $\mathbf{q}_g$ are parameterized in the frozen eigenframe:
\begin{equation}
\mathbf{x}_g = \boldsymbol{\mu}_k + R_k \bigl(\mathbf{b}_k \odot \tanh \boldsymbol{\xi}_g\bigr), \quad
\mathbf{q}_g = \mathbf{q}_k \otimes \frac{\boldsymbol{\rho}_g}{\lVert \boldsymbol{\rho}_g \rVert},
\end{equation}
where $\boldsymbol{\xi}_g \in \mathbb{R}^3$ and $\boldsymbol{\rho}_g \in \mathbb{R}^4 \setminus \{\mathbf{0}\}$ are optimized latent variables, $\mathbf{q}_k$ is the quaternion of $R_k$, $\otimes$ denotes quaternion multiplication, and $\odot$ and $\tanh$ act componentwise. The half-width bound $\mathbf{b}_k$ adapts to the cell class:
\begin{equation}
\mathbf{b}_k = \begin{cases}
(1.2s,\; 1.2s,\; \epsilon_k)^\top, & \text{planar}, \\
0.65s\,\mathbf{1}, & \text{linear or volumetric},
\end{cases}
\end{equation}
with $\epsilon_k = \operatorname{clip}(2\sigma_3,\, 1.5\text{ cm},\, 4\text{ cm})$. Because $|\tanh x| \le 1$, planar centers satisfy $|\mathbf{n}_k^\top (\mathbf{x}_g - \boldsymbol{\mu}_k)| \le \epsilon_k$ relative to the fitted plane while sliding tangentially. Margins beyond $\pm 0.5s$ let neighboring cells overlap smoothly without seam artifacts (Fig.~2). Free Gaussians in LiDAR-blind regions remain in world coordinates, while rotations and scales are regularized (Section~III-D). Cell parameters receive no gradients, and (1) is implemented in CUDA with analytic derivatives.

Split and cloned Gaussians inherit parent cell $k$ and perturb $\boldsymbol{\xi}_g$ rather than world position, with zero normal perturbation for planar discs. Planar discs bypass aspect-ratio pruning and normal-axis 3D smoothing~\cite{ref44}, while a flatness penalty limits their normal scale and tilt away from $\mathbf{n}_k$.

\begin{figure}[!t]
\centering
\includegraphics[width=1\columnwidth]{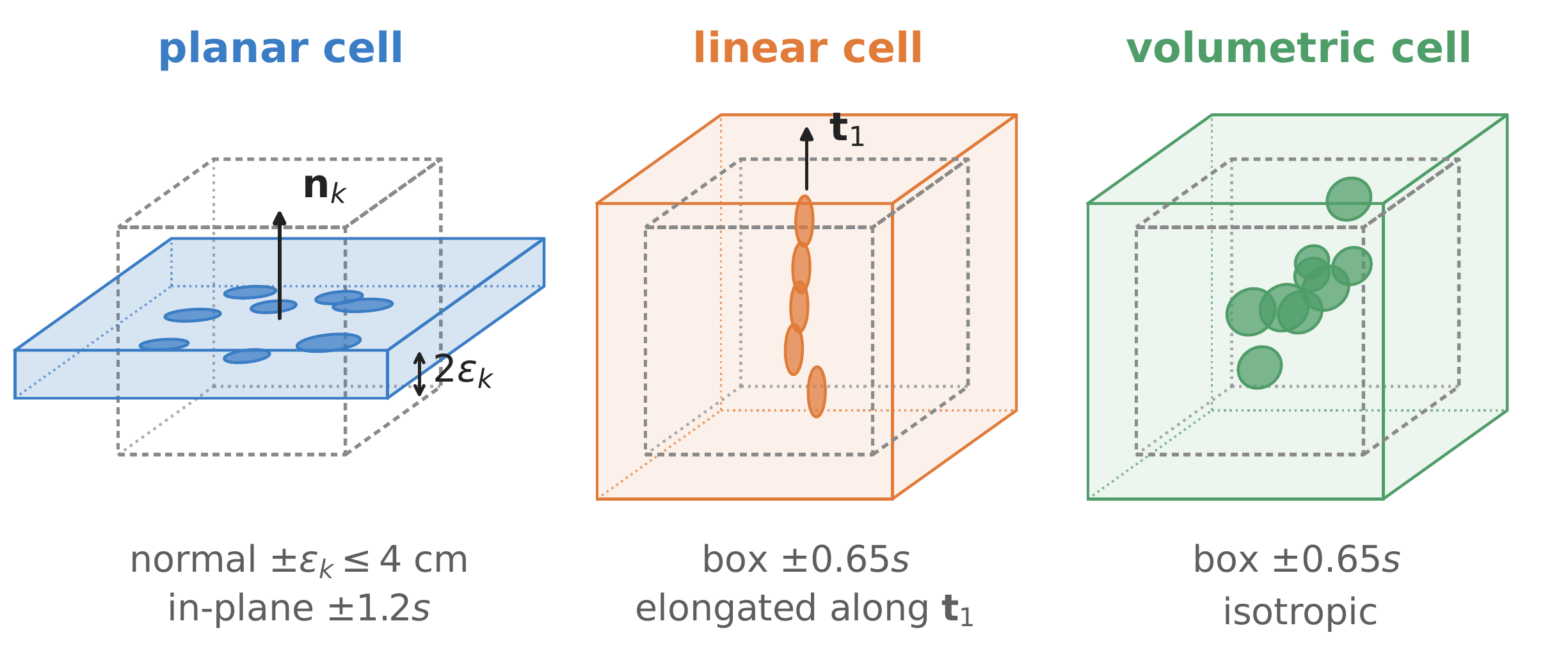}
\caption{\textbf{Cell-bounded Gaussians in (2) shown in oblique projection.} Dashed lines show the NDT cell ($s = 0.5\text{ m}$); shaded volumes mark admissible centers. Planar discs slide within $\pm 1.2s$ (truncated) while staying within $\pm \epsilon_k \le 4\text{ cm}$ of the plane; linear and volumetric centers stay within $\pm 0.65s$.}
\end{figure}

\subsection{Map-Consistent Supervision}

A sky label implies that the viewing ray intersects no physical surface, whereas a dynamic label implies that the object is absent from the static scene. Wherever reliable LiDAR geometry exists, we test both hypotheses against the static map to correct contradictory masks while retaining original labels elsewhere.

\textbf{Map-guided semantic mask correction.} When keyframe scans are available, we remove moving-object traces via multi-keyframe ray casting~\cite{ref23}. Voxels repeatedly traversed by free-space rays relative to occupancy are discarded within a height band above ground, excluding grazing rays near planes.

SAM~3~\cite{ref45} predicts initial sky and dynamic masks from text prompts, with dynamic masks slightly dilated. The static map exposes two systematic errors. First, dark or textureless indoor structures such as ceilings and displays are often mislabeled as sky. We revoke the sky label whenever projected static geometry covers at least a fraction $\tau_{\mathrm{sky}}$ of the $7 \times 7$ neighborhood around pixel $\mathbf{u} \in \mathbb{R}^2$:
\begin{equation}
m_{\mathrm{sky}}(\mathbf{u}) \leftarrow m_{\mathrm{sky}}(\mathbf{u}) \land \bigl[\kappa(\mathbf{u}) < \tau_{\mathrm{sky}}\bigr],
\end{equation}
where $\kappa(\mathbf{u})$ is local static-map coverage; very dark frames also disable sky labeling. Second, dynamic prompts often mark stationary objects such as statues or parked vehicles, which appear consistently in both the current scan and the static map. We extract connected components on the dilated dynamic mask and erode each component $c$ to evaluate scan--map agreement strictly on interior pixels. Let $H_c$ count interior pixels with valid scan depth and $A_c$ count those agreeing with the static map within $0.35\text{ m}$. We restore the entire component $c$ to static if
\begin{equation}
H_c \ge H_{\min} \quad \text{and} \quad A_c \ge \tau_{\mathrm{agree}} H_c.
\end{equation}
Without per-frame scans, (4) leaves dynamic masks unchanged. Remaining dynamic pixels are excluded from losses, and sky pixels are penalized toward zero opacity.

\textbf{Occlusion-aware depth completion.} Using the planar-patch z-buffer of Section~III-A, we project static map points into each training view and discard points behind planar patches. A $5 \times 5$ local-minimum filter then suppresses background returns bleeding past sparse foreground edges, producing $D_v^{\mathrm{map}}$.

In LiDAR-blind regions, we prompt PromptDA~\cite{ref46} with $D_v^{\mathrm{map}}$ (clearing dynamic pixels and setting sky far) and align its output via a Huber-robust affine fit and smooth residual field. Following~\cite{ref4}, median completed depths in sparse-LiDAR patches propose world-coordinate free Gaussians, skipping sky, dynamic, or LiDAR-covered patches. Each candidate center $\mathbf{p} \in \mathbb{R}^3$ is checked across four neighboring training views (two preceding, two following). We reject $\mathbf{p}$ if it projects onto sky, a dynamic mask, or LiDAR-measured free space in any neighbor $j$:
\begin{equation}
z_j(\mathbf{p}) < \ell_j - \max\bigl(0.35\text{ m},\, 0.08\,\ell_j\bigr),
\end{equation}
where $z_j(\mathbf{p})$ and $\ell_j$ are candidate and LiDAR depths in view $j$. At least one neighbor must also confirm $z_j(\mathbf{p})$ against its reference depth within a range-adaptive tolerance.

\subsection{Spatiotemporal Self-Calibration}

\textbf{Pose error decomposition.} Extrinsic errors are shared across views. The pose error induced by a fixed clock offset depends on camera motion, whereas trajectory drift varies by frame. Let $T_{cw,v} \in SE(3)$ denote the nominal world-to-camera pose of view $v$ at timestamp $t_v$. We apply a left perturbation combining global extrinsic correction $\boldsymbol{\delta}_{\mathrm{ext}} \in \mathbb{R}^6$, global time offset $\Delta t$, and per-frame residual $\boldsymbol{\delta}_{i(v)} \in \mathbb{R}^6$:
\begin{equation}
T'_{cw,v} = \exp\bigl(\boldsymbol{\delta}_v^{\wedge}\bigr)\, T_{cw,v}, \quad
\boldsymbol{\delta}_v = \boldsymbol{\delta}_{\mathrm{ext}} - \Delta t\,\boldsymbol{\zeta}_v + \boldsymbol{\delta}_{i(v)},
\end{equation}
where $(\cdot)^{\wedge}\!:\mathbb{R}^6 \to \mathfrak{se}(3)$ and $\boldsymbol{\zeta}_v \in \mathbb{R}^6$ is the camera body twist from $\pm 10\text{ ms}$ central differences of the trajectory~\cite{ref47}. Identifying $\Delta t$ requires motion variation, since $-\Delta t\,\boldsymbol{\zeta}_v$ vanishes for a static camera and couples with translation under constant-velocity motion~\cite{ref11}. Equation~(6) moves only cameras while bounded Gaussians remain in the map frame; rotations use the rotation exponential and translations sum directly, matching (6) to first order.

Because shifting all $\boldsymbol{\delta}_i$ by a constant and subtracting it from $\boldsymbol{\delta}_{\mathrm{ext}}$ leaves (6) unchanged, we enforce a zero-mean gauge constraint after every update:
\begin{equation}
\bar{\boldsymbol{\delta}} = \frac{1}{N}\sum_{i=1}^{N} \boldsymbol{\delta}_i, \quad
\boldsymbol{\delta}_i \leftarrow \boldsymbol{\delta}_i - \bar{\boldsymbol{\delta}}, \quad
\boldsymbol{\delta}_{\mathrm{ext}} \leftarrow \boldsymbol{\delta}_{\mathrm{ext}} + \bar{\boldsymbol{\delta}}.
\end{equation}
Shared errors thus accumulate in $\boldsymbol{\delta}_{\mathrm{ext}}$, while $\boldsymbol{\delta}_i$ models clamped, temporally regularized trajectory drift. Exposure variations use zero-mean bilateral grids~\cite{ref48}.

\textbf{Two-stage calibration and pose interpolation.} Because smoothly varying residuals $\boldsymbol{\delta}_i$ can still absorb part of $-\Delta t\,\boldsymbol{\zeta}_v$, Stage~1 first fits a temporary bounded model using photometric loss alone to estimate $\boldsymbol{\delta}_{\mathrm{ext}}$ and $\Delta t$. If any correction exceeds its trigger threshold, all poses are updated and depth targets and initialization are rebuilt. Stage~2 resets calibration increments, enables global calibration after $\approx 1.5$ epochs, and activates $\boldsymbol{\delta}_i$ after $\approx 4$ epochs.

At a novel-view timestamp $t$ between training frames $i_0$ and $i_1$, we transfer trajectory corrections by linear interpolation:
\begin{equation}
\boldsymbol{\delta}(t) = (1 - a)\,\boldsymbol{\delta}_{i_0} + a\,\boldsymbol{\delta}_{i_1}, \quad
a = \frac{t - t_{i_0}}{t_{i_1} - t_{i_0}},
\end{equation}
combined with $(\boldsymbol{\delta}_{\mathrm{ext}}, \Delta t)$ and twist $\boldsymbol{\zeta}(t)$ in (6). Exposure grids are interpolated identically, and no test image enters any loss.

\subsection{Training Objective}

At normalized training progress $\tau \in [0, 1]$, the Stage-2 view objective is
\begin{equation}
\begin{aligned}
\mathcal{L} ={}& \mathcal{L}_{\mathrm{rgb}} + \lambda_L(\tau)\mathcal{L}_{\mathrm{lidar}} + \lambda_P \mathcal{L}_{\mathrm{prior}} \\
& + \lambda_{\mathrm{fs}}\mathcal{L}_{\mathrm{fs}} + \lambda_{\mathrm{dist}}\mathcal{L}_{\mathrm{dist}} + \mathcal{L}_{\mathrm{sky}} + \mathcal{R}.
\end{aligned}
\end{equation}
Here $\mathcal{L}_{\mathrm{rgb}}$ combines edge-weighted $\ell_1$, D-SSIM~\cite{ref1}, and an image-gradient penalty. Expected depth $\widehat{D}$ is rendered via ray--ellipsoid intersections~\cite{ref49} and supervised against $D_v^L$ (the per-pixel minimum over $D_v^{\mathrm{map}}$, planar patches, and up to five recent scans). Specifically, $\mathcal{L}_{\mathrm{lidar}}$ uses $0.65\,|\log \widehat{D} - \log D_v^L| + 0.35\,\phi_{0.25}(\widehat{D} - D_v^L)$ with $0.25\text{ m}$ Huber loss $\phi_{0.25}$, while $\mathcal{L}_{\mathrm{prior}}$ applies log-depth supervision on completed depths in blind pixels. The free-space term $\mathcal{L}_{\mathrm{fs}}$ penalizes blending weights beyond $\max(0.25\text{ m},\, 0.03 D_v^L)$ in front of $D_v^L$, $\mathcal{L}_{\mathrm{dist}}$~\cite{ref27,ref50} concentrates ray weights near surfaces, and $\mathcal{L}_{\mathrm{sky}}$ suppresses sky opacity while dynamic pixels are masked out. Regularizer $\mathcal{R}$ constrains planar flatness, spherical harmonics, free opacity, pose residuals, and exposure grids. Densification follows AbsGS~\cite{ref51} with Mip-Splatting anti-aliasing~\cite{ref44}.

\section{Experiments}

\begin{table*}[!t]\centering\caption{Novel-View Synthesis on Four Public Datasets}
{\fontsize{7.7}{9.1}\selectfont\setlength{\tabcolsep}{0.55pt}\renewcommand{\arraystretch}{1.05}\noindent
\begin{tabular*}{\linewidth}{@{\extracolsep{\fill}}llcccccccccccc@{}}
\toprule
\multicolumn{2}{l}{\textit{(a)}} & \multicolumn{3}{c}{\textbf{CBD}} & \multicolumn{3}{c}{\textbf{Retail}} & \multicolumn{3}{c}{\textbf{New College}} & \multicolumn{3}{c}{\textbf{Keble}} \\
\cmidrule(lr){3-5}\cmidrule(lr){6-8}\cmidrule(lr){9-11}\cmidrule(lr){12-14}
\makebox[10.1em][l]{Method} & Mode & PSNR$\uparrow$ & SSIM$\uparrow$ & LPIPS$\downarrow$ & PSNR$\uparrow$ & SSIM$\uparrow$ & LPIPS$\downarrow$ & PSNR$\uparrow$ & SSIM$\uparrow$ & LPIPS$\downarrow$ & PSNR$\uparrow$ & SSIM$\uparrow$ & LPIPS$\downarrow$ \\\midrule
MonoGS~\cite{ref55} & Online & 17.11 & 0.630 & 0.640 & 18.74 & 0.574 & 0.537 & 14.31 & 0.235 & 0.539 & 16.18 & 0.509 & 0.411 \\
Co-SLAM~\cite{ref56} & Online & 18.16 & 0.508 & 0.644 & 17.32 & 0.375 & 0.669 & 17.06 & 0.595 & 0.460 & 17.18 & 0.624 & 0.426 \\
MM3DGS-SLAM~\cite{ref57} & Online & 22.13 & 0.812 & 0.126 & 21.55 & 0.694 & 0.162 & \multicolumn{3}{c}{Failed} & \multicolumn{3}{c}{Failed} \\
Gaussian-LIC~\cite{ref3} & Online & 25.16 & 0.851 & 0.104 & 24.15 & 0.770 & 0.128 & 27.55 & 0.879 & 0.137 & 28.29 & 0.904 & 0.120 \\
Gaussian-LIC2~\cite{ref4} & Online & 25.20 & 0.851 & 0.103 & 24.37 & 0.775 & 0.121 & 25.43 & 0.864 & 0.161 & 26.56 & 0.884 & 0.144 \\
LIC2 (repro.) & Online & 25.42 & 0.853 & 0.100 & 24.23 & 0.773 & 0.122 & \multicolumn{3}{c}{--} & \multicolumn{3}{c}{--} \\
\midrule
3DGS (LiDAR)~\cite{ref1} & Offline & \textit{27.73} & \textit{0.901} & \textit{0.059} & \textit{29.66} & \textit{0.917} & \textit{0.047} & \textit{26.36} & \textit{0.864} & \textit{0.140} & \textit{25.70} & \textit{0.862} & \textit{0.126} \\
GS-SDF~\cite{ref17} & Offline & 26.88 & 0.893 & 0.097 & 29.76 & 0.913 & \underline{0.042} & \underline{28.70} & \underline{0.854} & \underline{0.173} & 27.41 & 0.850 & \underline{0.150} \\
LetsGo~\cite{ref6} & Offline & \textit{25.11} & \textit{0.870} & \textit{0.079} & \textit{25.96} & \textit{0.891} & \textit{0.075} & \textit{26.12} & \textit{0.809} & \textit{0.196} & \textit{26.44} & \textit{0.830} & \textit{0.168} \\
FastGS (LiDAR)~\cite{ref64} & Offline & 28.46 & \underline{0.905} & \underline{0.059} & \underline{30.40} & \underline{0.922} & 0.043 & 28.17 & 0.843 & 0.197 & \underline{28.96} & \underline{0.868} & 0.152 \\
EnerGS~\cite{ref65} & Offline & \underline{28.66} & 0.903 & 0.067 & 28.67 & 0.883 & 0.092 & 27.50 & 0.827 & 0.219 & 27.78 & 0.849 & 0.176 \\
\textbf{Lightning-GS} & Offline & \textbf{32.71} & \textbf{0.942} & \textbf{0.021} & \textbf{31.40} & \textbf{0.925} & \textbf{0.040} & \textbf{30.19} & \textbf{0.876} & \textbf{0.086} & \textbf{29.28} & \textbf{0.872} & \textbf{0.075} \\
\bottomrule\end{tabular*}
\par\vspace{5pt}\noindent
\begin{tabular*}{\linewidth}{@{\extracolsep{\fill}}llcccccccccccc@{}}
\toprule
\multicolumn{2}{l}{\textit{(b)}} & \multicolumn{3}{c}{\textbf{Observatory}} & \multicolumn{3}{c}{\textbf{Bodleian}} & \multicolumn{3}{c}{\textbf{VBR Campus}} & \multicolumn{3}{c}{\textbf{S3E Square 2}} \\
\cmidrule(lr){3-5}\cmidrule(lr){6-8}\cmidrule(lr){9-11}\cmidrule(lr){12-14}
\makebox[10.1em][l]{Method} & Mode & PSNR$\uparrow$ & SSIM$\uparrow$ & LPIPS$\downarrow$ & PSNR$\uparrow$ & SSIM$\uparrow$ & LPIPS$\downarrow$ & PSNR$\uparrow$ & SSIM$\uparrow$ & LPIPS$\downarrow$ & PSNR$\uparrow$ & SSIM$\uparrow$ & LPIPS$\downarrow$ \\\midrule
MonoGS & Online & 17.42 & 0.583 & 0.477 & 16.28 & 0.500 & 0.490 & 16.23 & 0.546 & 0.525 & 11.96 & 0.285 & 0.640 \\
Co-SLAM & Online & 15.41 & 0.617 & 0.429 & 16.23 & 0.636 & 0.429 & 15.53 & 0.530 & 0.521 & 12.96 & 0.344 & 0.536 \\
MM3DGS-SLAM & Online & \multicolumn{3}{c}{Failed} & \multicolumn{3}{c}{Failed} & 14.94 & 0.536 & 0.397 & \multicolumn{3}{c}{Failed} \\
Gaussian-LIC & Online & 27.52 & 0.914 & 0.126 & 24.88 & 0.875 & 0.181 & 21.14 & 0.738 & 0.294 & 20.96 & 0.649 & 0.368 \\
Gaussian-LIC2 & Online & 21.73 & 0.854 & 0.212 & 25.37 & 0.883 & 0.160 & 17.01 & 0.678 & 0.347 & 20.74 & 0.661 & 0.323 \\
\midrule
3DGS (LiDAR) & Offline & \textit{24.84} & \textit{0.820} & \textit{0.142} & \textit{25.13} & \textit{0.874} & \textit{0.137} & \textit{22.38} & \textit{0.792} & \textit{0.191} & 20.76 & 0.653 & 0.292 \\
GS-SDF & Offline & \underline{27.98} & \underline{0.841} & \underline{0.148} & \underline{29.07} & \underline{0.882} & \underline{0.151} & 25.83 & 0.832 & 0.152 & \underline{22.68} & \underline{0.671} & \underline{0.273} \\
LetsGo & Offline & \textit{26.18} & \textit{0.804} & \textit{0.159} & \textit{25.88} & \textit{0.826} & \textit{0.205} & \textit{26.06} & \textit{0.829} & \textit{0.102} & 22.31 & 0.654 & 0.300 \\
FastGS (LiDAR) & Offline & 27.39 & 0.828 & 0.175 & 27.36 & 0.839 & 0.239 & 26.82 & 0.847 & \underline{0.102} & 22.49 & 0.641 & 0.345 \\
EnerGS & Offline & 26.98 & 0.819 & 0.199 & 26.58 & 0.828 & 0.252 & \underline{27.13} & \underline{0.849} & 0.117 & 21.03 & 0.607 & 0.398 \\
\textbf{Lightning-GS} & Offline & \textbf{28.55} & \textbf{0.844} & \textbf{0.096} & \textbf{29.75} & \textbf{0.902} & \textbf{0.101} & \textbf{29.92} & \textbf{0.902} & \textbf{0.064} & \textbf{25.65} & \textbf{0.754} & \textbf{0.190} \\
\bottomrule\end{tabular*}\par}
\par\smallskip\parbox{\linewidth}{\footnotesize Bold and underlining mark the best and second-best offline scores. We exclude italicized runs and all online systems from ranking. The first five online rows for CBD and Retail use published scores~\cite{ref4}. On Oxford Spires, VBR, and S3E, Gaussian-LIC and Gaussian-LIC2 use full images from subsets of the test views. Failed denotes trajectory divergence.}
\end{table*}

\begin{figure*}[!t]
\centering
\begin{minipage}{.80\linewidth}\centering%
\begingroup
\sffamily
\setlength{\unitlength}{\dimexpr\linewidth/2506\relax}%
\begin{picture}(2506,1157)
\put(80,0){\includegraphics[clip,trim=16.45bp 0bp 0bp 0bp,width=2426\unitlength,height=1157\unitlength]{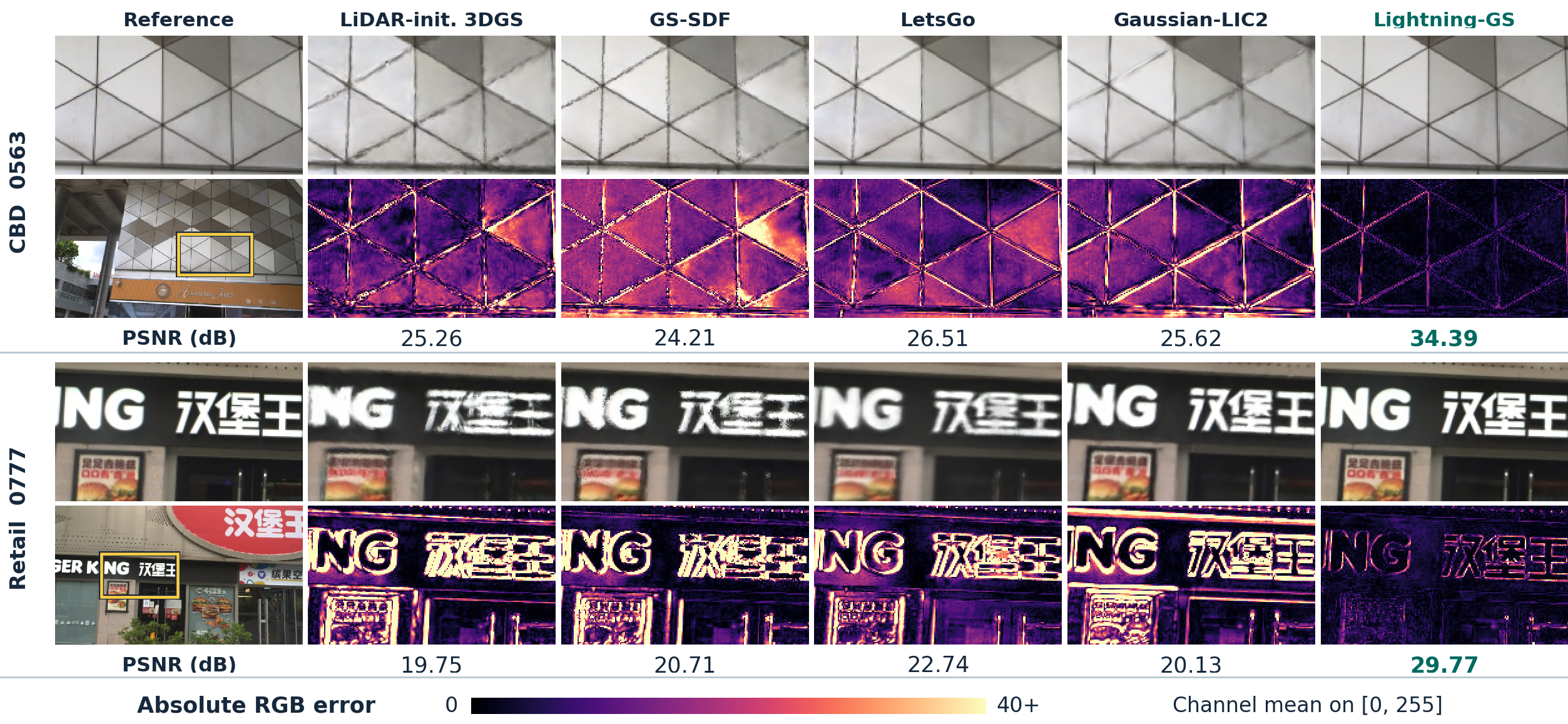}}%
\put(36,850){\makebox(0,0){\rotatebox{90}{\shortstack{%
   {\bfseries\fontsize{32\unitlength}{34\unitlength}\selectfont CBD}\\[5\unitlength]%
   {\mdseries\fontsize{28\unitlength}{30\unitlength}\selectfont Frame 0563}}}}}%
\put(36,359){\makebox(0,0){\rotatebox{90}{\shortstack{%
   {\bfseries\fontsize{32\unitlength}{34\unitlength}\selectfont Retail}\\[5\unitlength]%
   {\mdseries\fontsize{28\unitlength}{30\unitlength}\selectfont Frame 0777}}}}}%
\end{picture}%
\endgroup%
\end{minipage}
\caption{\textbf{Novel-view synthesis on the FAST-LIVO2 dataset.} The crops show a facade joint in CBD (top) and storefront lettering in Retail (bottom). Error maps show the mean absolute error across RGB channels at each pixel.}
\end{figure*}

\begin{table*}[!t]\centering\caption{Novel-View Synthesis on Six Self-Collected Sequences}
{\fontsize{7.7}{9.1}\selectfont\setlength{\tabcolsep}{0.55pt}\renewcommand{\arraystretch}{1.05}\noindent
\begin{tabular*}{\linewidth}{@{\extracolsep{\fill}}llccccccccc@{}}
\toprule
\multicolumn{2}{l}{\textit{(a)}} & \multicolumn{3}{c}{\textbf{SWLS-H70 Hall}} & \multicolumn{3}{c}{\textbf{SLAM100 Hall}} & \multicolumn{3}{c}{\textbf{Q9000 HNZZ}} \\
\cmidrule(lr){3-5}\cmidrule(lr){6-8}\cmidrule(lr){9-11}
Method & Mode & PSNR$\uparrow$ & SSIM$\uparrow$ & LPIPS$\downarrow$ & PSNR$\uparrow$ & SSIM$\uparrow$ & LPIPS$\downarrow$ & PSNR$\uparrow$ & SSIM$\uparrow$ & LPIPS$\downarrow$ \\\midrule
3DGS (LiDAR) & Offline & \underline{24.25} & 0.868 & \underline{0.174} & 19.17 & 0.664 & \underline{0.415} & 27.07 & \underline{0.853} & \underline{0.284} \\
GS-SDF & Offline & 24.02 & 0.868 & 0.189 & \underline{20.00} & \underline{0.694} & 0.449 & \underline{28.09} & 0.852 & 0.302 \\
LetsGo & Offline & 17.59 & 0.806 & 0.313 & 19.18 & 0.679 & 0.485 & 23.80 & 0.798 & 0.385 \\
FastGS (LiDAR) & Offline & 24.09 & \underline{0.870} & 0.193 & 19.05 & 0.676 & 0.459 & 26.77 & 0.839 & 0.329 \\
EnerGS & Offline & 22.71 & 0.857 & 0.240 & 18.92 & 0.683 & 0.474 & 25.99 & 0.832 & 0.335 \\
\textbf{Lightning-GS} & Offline & \textbf{24.37} & \textbf{0.871} & \textbf{0.148} & \textbf{20.61} & \textbf{0.695} & \textbf{0.407} & \textbf{28.89} & \textbf{0.865} & \textbf{0.245} \\
\bottomrule\end{tabular*}
\par\vspace{5pt}\noindent
\begin{tabular*}{\linewidth}{@{\extracolsep{\fill}}llccccccccc@{}}
\toprule
\multicolumn{2}{l}{\textit{(b)}} & \multicolumn{3}{c}{\textbf{Q9000 Guandu}} & \multicolumn{3}{c}{\textbf{Q9000 Courtyard}} & \multicolumn{3}{c}{\textbf{Community}} \\
\cmidrule(lr){3-5}\cmidrule(lr){6-8}\cmidrule(lr){9-11}
Method & Mode & PSNR$\uparrow$ & SSIM$\uparrow$ & LPIPS$\downarrow$ & PSNR$\uparrow$ & SSIM$\uparrow$ & LPIPS$\downarrow$ & PSNR$\uparrow$ & SSIM$\uparrow$ & LPIPS$\downarrow$ \\\midrule
3DGS (LiDAR) & Offline & 18.16 & 0.427 & 0.612 & \underline{22.87} & \underline{0.767} & \underline{0.279} & 18.47 & \underline{0.378} & \underline{0.486} \\
GS-SDF & Offline & \underline{19.38} & \underline{0.437} & \underline{0.592} & 22.27 & 0.731 & 0.354 & \underline{18.69} & 0.376 & 0.500 \\
LetsGo & Offline & 18.32 & 0.418 & 0.648 & 18.25 & 0.616 & 0.506 & 18.18 & 0.364 & 0.527 \\
FastGS (LiDAR) & Offline & 18.54 & 0.425 & 0.625 & 21.29 & 0.697 & 0.413 & 18.36 & 0.364 & 0.541 \\
EnerGS & Offline & 18.62 & 0.426 & 0.620 & 19.93 & 0.669 & 0.451 & 18.01 & 0.353 & 0.557 \\
\textbf{Lightning-GS} & Offline & \textbf{19.53} & \textbf{0.439} & \textbf{0.550} & \textbf{24.39} & \textbf{0.792} & \textbf{0.229} & \textbf{19.52} & \textbf{0.425} & \textbf{0.390} \\
\bottomrule\end{tabular*}\par}
\par\smallskip\parbox{\linewidth}{\footnotesize Bold and underlining indicate the best and second-best offline scores.}
\end{table*}

\begin{figure*}[!t]
\centering
\begin{minipage}{.82\linewidth}\centering%
\begingroup
\sffamily
\setlength{\unitlength}{\dimexpr\linewidth/2102\relax}%
\begin{picture}(2102,1146)
\put(80,0){\includegraphics[clip,trim=16.45bp 0bp 0bp 0bp,width=2022\unitlength,height=1146\unitlength]{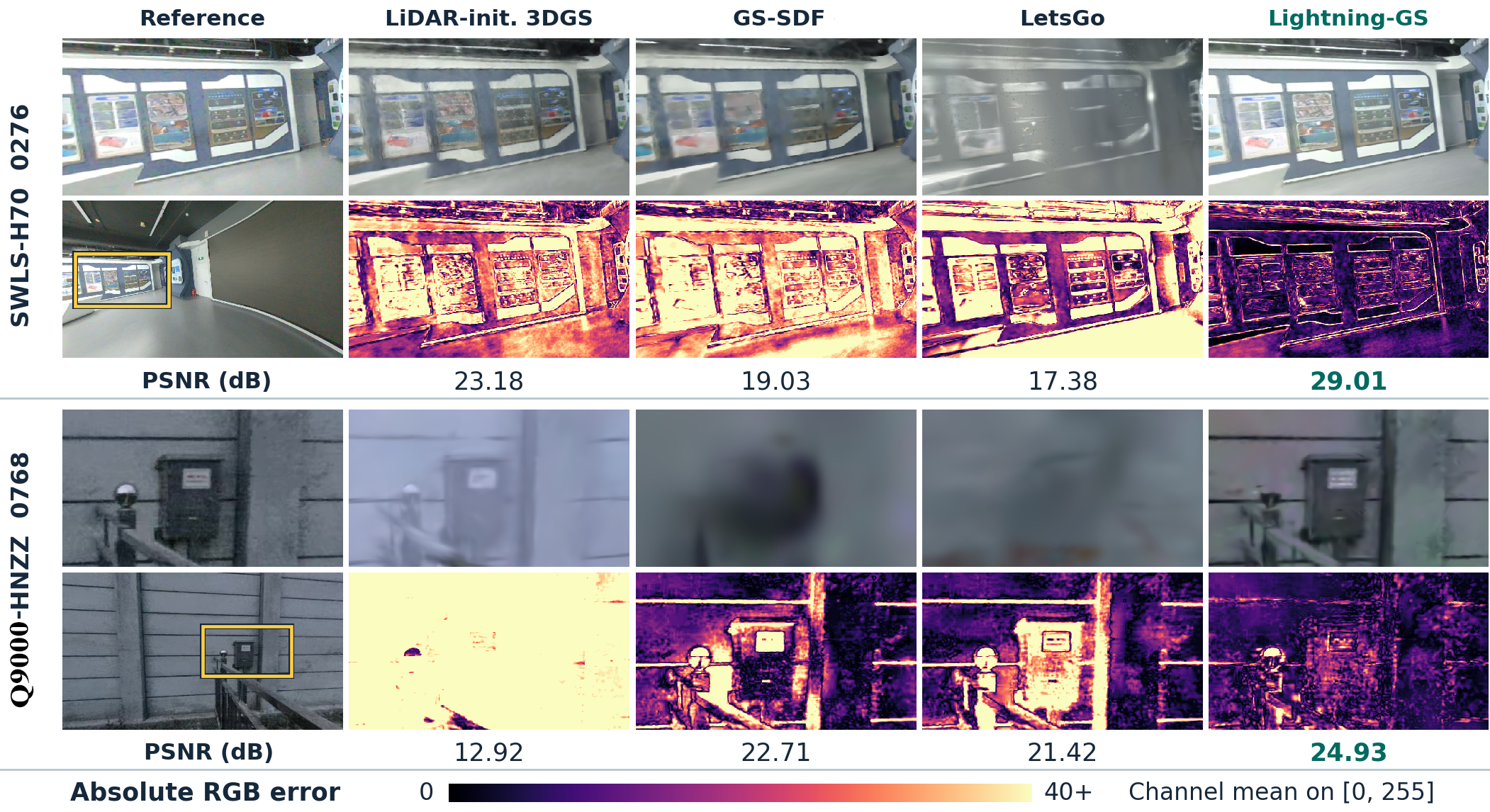}}%
\put(36,840){\makebox(0,0){\rotatebox{90}{\shortstack{%
   {\bfseries\fontsize{32\unitlength}{34\unitlength}\selectfont SWLS-H70 Hall}\\[5\unitlength]%
   {\mdseries\fontsize{28\unitlength}{30\unitlength}\selectfont Frame 0276}}}}}%
\put(36,369){\makebox(0,0){\rotatebox{90}{\shortstack{%
   {\bfseries\fontsize{32\unitlength}{34\unitlength}\selectfont Q9000 HNZZ}\\[5\unitlength]%
   {\mdseries\fontsize{28\unitlength}{30\unitlength}\selectfont Frame 0768}}}}}%
\end{picture}%
\endgroup%
\end{minipage}
\caption{\textbf{Novel-view synthesis on self-collected sequences.} The crops show indoor display panels in SWLS-H70 Hall (top) and outdoor substation equipment in Q9000 HNZZ (bottom).}
\end{figure*}

\subsection{Experimental Setup}

\textbf{Datasets and splits.} We evaluate eight sequences from FAST-LIVO2~\cite{ref52}, Oxford Spires~\cite{ref53}, VBR~\cite{ref8}, and S3E~\cite{ref54}, and six sequences recorded with handheld scanners and a quadruped robot. For offline reconstruction, we train on every fifth frame of the public sequences~\cite{ref3} and every other frame of our recordings. The remaining frames serve as test views.

\textbf{Comparison protocol.} In Tables~I and II, ranked offline methods share the initial trajectory and frame split for each sequence and may refine poses during training. FAST-LIVO2 provides the initial poses for all eight public sequences. Online systems estimate their own trajectories. In the 30K runs, Lightning-GS samples 30,000 views, whereas FastGS and EnerGS each perform 30,000 iterations.

\textbf{Evaluation metrics.} We average PSNR, SSIM, and LPIPS over test views. Tables~I and II compare the final Lightning-GS output with native baseline renderings. Figures~3 and 4 illustrate separate runs with different pose inputs. On Oxford Spires, we also measure surface coverage against terrestrial laser scans (TLS).

\subsection{Comparison with State-of-the-Art Methods}

\subsubsection{Public Benchmarks}
Across all eight public sequences, Lightning-GS leads the ranked offline methods in PSNR, SSIM, and LPIPS (Table~I). Its mean PSNR gain over the strongest eligible baseline per sequence is $1.73\text{ dB}$, ranging from $0.31\text{ dB}$ on Keble College to $4.05\text{ dB}$ on CBD. Figure~3 illustrates the differences along facade joints and letter contours.

\subsubsection{Self-Collected Data}
The same trend holds across all six self-collected sequences (Table~II). Lightning-GS leads on all three metrics, with a mean PSNR gain of $0.67\text{ dB}$ over the strongest baseline per sequence. The largest gain is $1.52\text{ dB}$ on \mbox{Q9000 Courtyard}. Figure~4 shows how the methods reproduce display borders and equipment outlines.

\subsection{Ablation Studies}
\subsubsection{Effect of NDT Cell-Based Initialization}

NDT cell-based initialization with bounded Gaussian centers improves surface coverage and novel-view PSNR over random, per-point, and voxel covariance~\cite{ref2} initialization on all three Oxford Spires sequences (Table~III). For each sequence, we align the LiDAR map to the reference scan using the two trajectories and rigid ICP, then apply the same transform to all four reconstructions.

The 10-cm F-score ranges from $0.339$ to $0.563$ with our method and from $0.229$ to $0.312$ with per-point initialization. Planar templates fill gaps between LiDAR returns. On Keble, for example, recall rises from $0.19$ to $0.41$ while precision remains near $0.9$.

Figure~5 shows this effect along a window edge. The reconstructed surface is more continuous, and the median absolute depth error in the crop drops from $23.7$ to $6.9\text{ cm}$ relative to per-point initialization.

\begin{table}[!t]
\centering
\caption{Ablation of NDT Cell-Based Initialization on Oxford Spires}
{\fontsize{7.6}{8.8}\selectfont\setlength{\tabcolsep}{1.2pt}\renewcommand{\arraystretch}{1.08}
\begin{tabular*}{\linewidth}{@{\extracolsep{\fill}}lcccccc@{}}
\toprule
& \multicolumn{2}{c}{\textbf{Keble}} & \multicolumn{2}{c}{\textbf{Observatory}} & \multicolumn{2}{c}{\textbf{Bodleian}} \\
\cmidrule(lr){2-3}\cmidrule(lr){4-5}\cmidrule(lr){6-7}
Initialization & PSNR$\uparrow$ & F$\uparrow$ & PSNR$\uparrow$ & F$\uparrow$ & PSNR$\uparrow$ & F$\uparrow$ \\
\midrule
Random in map bounds & 24.83 & 0.010 & 24.90 & 0.013 & 22.91 & 0.003 \\
Per-point & 28.65 & 0.312 & 27.79 & 0.303 & 26.58 & 0.229 \\
Voxel covariance~\cite{ref2} & 28.21 & 0.154 & 27.59 & 0.134 & 26.37 & 0.081 \\
\addlinespace[1.5pt]
NDT cells (ours) & \textbf{28.72} & \textbf{0.563} & \textbf{27.95} & \textbf{0.486} & \textbf{26.88} & \textbf{0.339} \\
\bottomrule
\end{tabular*}}

\par\smallskip\parbox{\linewidth}{\footnotesize PSNR excludes sky pixels. F is the 10-cm F-score against TLS data downsampled to 5 cm and restricted to within $0.3\text{ m}$ of the map.}
\end{table}

\begin{figure*}[!t]
\centering
\begin{minipage}{.87\linewidth}\centering\includegraphics[width=\linewidth]{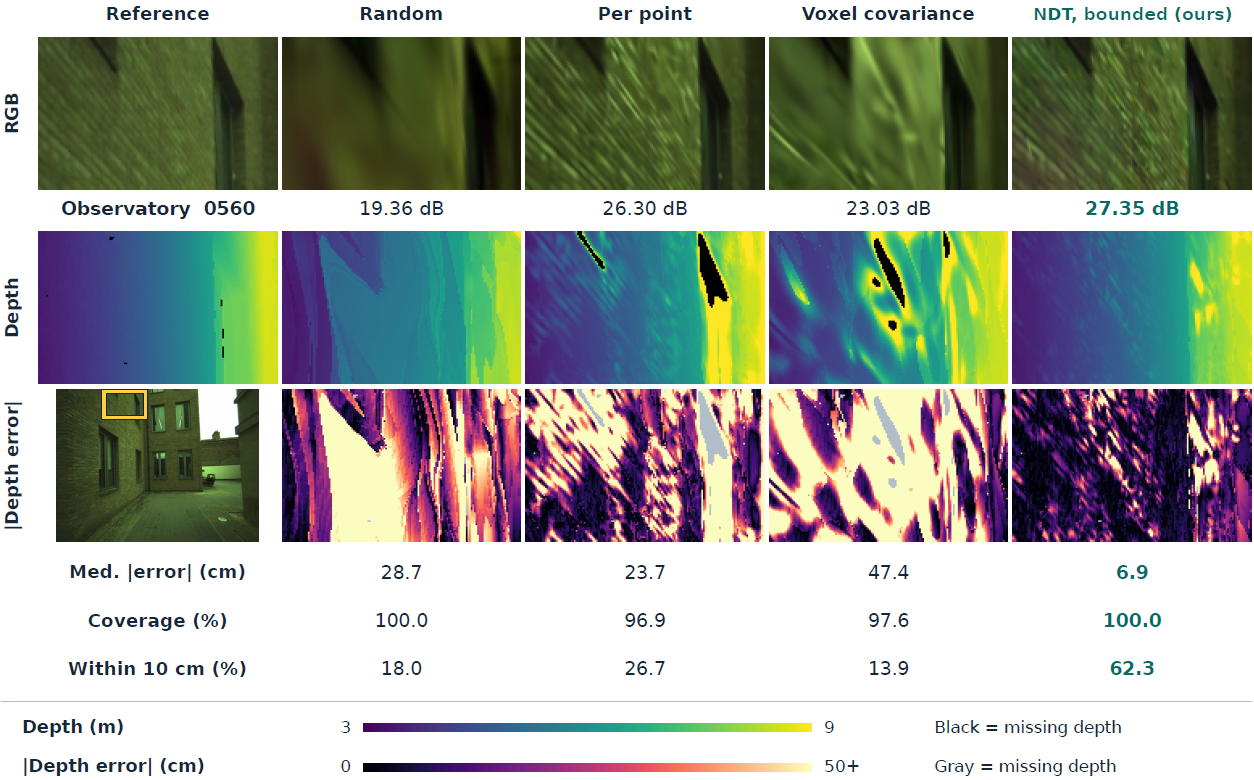}\end{minipage}
\par\vspace{6.5pt}
\caption{\textbf{NDT cell-based initialization on Oxford Spires (Observatory~0560).} Rows show RGB, depth, and absolute depth error for the indicated crop. Black in depth maps and gray in error maps denote missing values.}
\par\medskip\vspace{3pt}
\begin{minipage}[c]{.56\linewidth}\centering
\includegraphics[width=\linewidth]{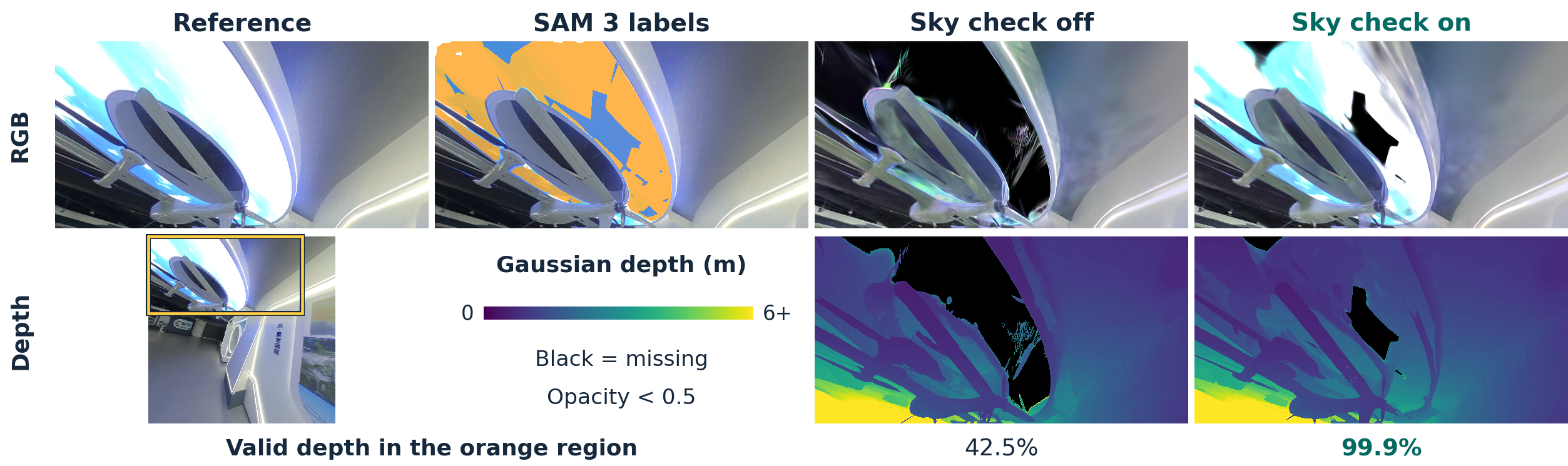}
\caption{\textbf{Sky-mask verification in SWLS-H70 Hall~1.} Orange marks pixels reclassified as static and blue marks retained sky labels. The lower row shows rendered depth.}
\end{minipage}%
\hfill\begin{minipage}[c]{.418\linewidth}\centering\TableCaptionType

\centering
\caption{PSNR Gains in Corrected Regions}
{\fontsize{7.7}{9.6}\selectfont\setlength{\tabcolsep}{1.3pt}\renewcommand{\arraystretch}{1.06}
\begin{tabular*}{\linewidth}{@{\extracolsep{\fill}}llc@{}}
\toprule
Mask & Scene & $\Delta$PSNR (dB) \\
\midrule
Sky & SWLS-H70 (Hall 1) & $+19.3$ \\
Sky & SWLS-H70 (Hall 2) & $+2.9$ \\
Dynamic & Quadruped 1 & $+3.89$ \\
Dynamic & Quadruped 2 & $+1.55$ \\
\bottomrule
\end{tabular*}}
\par\smallskip\parbox{\linewidth}{\footnotesize PSNR is evaluated on the same relabeled pixels before and after verification.}
\end{minipage}
\par\medskip
\begin{minipage}[c]{.56\linewidth}\centering
\includegraphics[width=\linewidth]{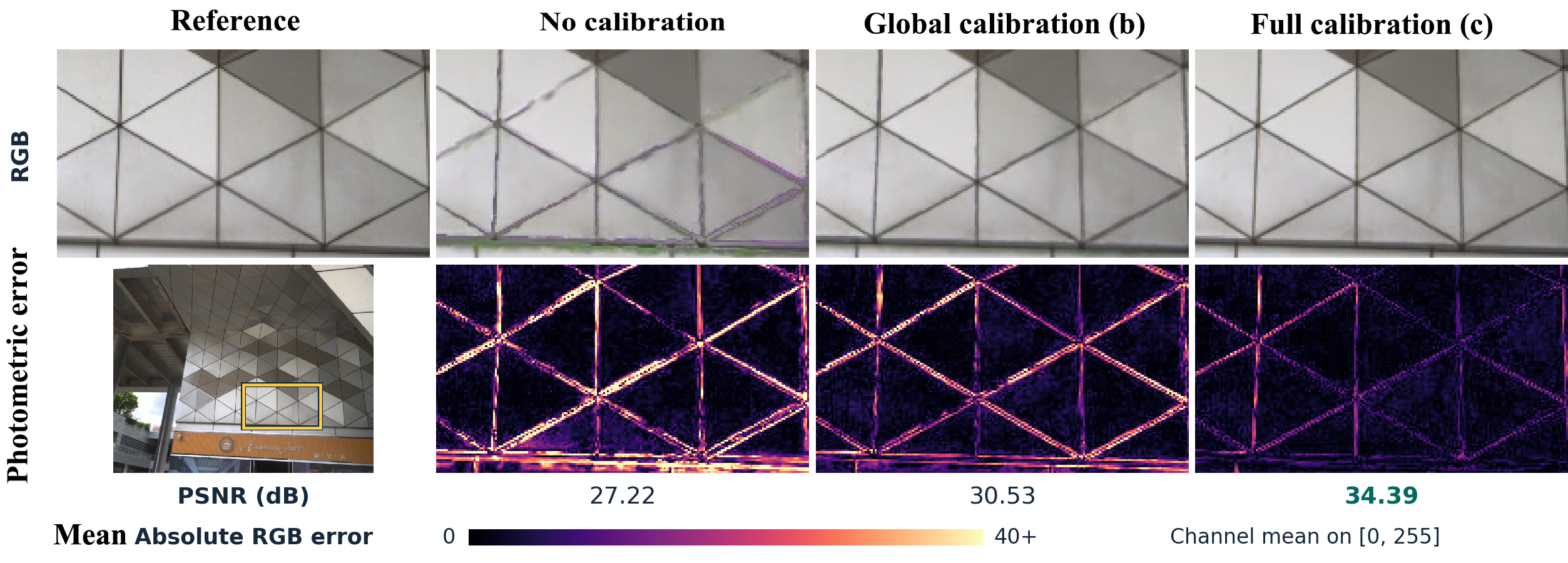}
\caption{\textbf{Self-calibration on CBD (frame 0563).} RGB crops (top) and mean absolute RGB errors (bottom) show the effect of global calibration and per-frame pose corrections.}
\end{minipage}%
\hfill\begin{minipage}[c]{.418\linewidth}\centering\TableCaptionType

\centering
\caption{Ablation of Self-Calibration on CBD\_Building\_01}
{\fontsize{7.7}{9.6}\selectfont\setlength{\tabcolsep}{1.1pt}\renewcommand{\arraystretch}{1.06}
\begin{tabular*}{\linewidth}{@{\extracolsep{\fill}}lccc@{}}
\toprule
Configuration & PSNR$\uparrow$ & SSIM$\uparrow$ & LPIPS$\downarrow$ \\
\midrule
No self-calibration & 27.45 & 0.862 & 0.108 \\
Global calibration & 29.67 & 0.906 & 0.059 \\
Full self-calibration & \textbf{30.82} & \textbf{0.921} & \textbf{0.029} \\
\bottomrule
\end{tabular*}}

\end{minipage}
\end{figure*}

\subsubsection{Effect of Map-Consistent Supervision}

Checking semantic masks against the static map restores supervision on surfaces mislabeled as sky or moving objects. PSNR improves in the relabeled regions in all four scenes (Table~IV).

For example, in SWLS-H70 Hall~1, the sky mask removes parts of the ceiling and an indoor display (Fig.~6). Restoring these pixels raises valid depth coverage (opacity $\ge 0.5$) in the corrected region from $42.5\%$ to $99.9\%$ and improves local PSNR by $19.3\text{ dB}$. Outdoors, restoring parked vehicles improves local PSNR by $3.89$ and $1.55\text{ dB}$ on the two quadruped sequences.

\subsubsection{Effect of Spatiotemporal Self-Calibration}

Global calibration reduces ghosting along structural edges. Correcting the remaining frame-specific pose errors further sharpens these edges (Fig.~7). On CBD, for example, estimating the extrinsics and time offset with edge weighting raises PSNR from $27.45$ to $29.67\text{ dB}$. Adding per-frame corrections raises PSNR to $30.82\text{ dB}$ and reduces LPIPS from $0.059$ to $0.029$ (Table~V).

\subsection{Efficiency}

Joint optimization accounts for about $90$--$94\%$ of reconstruction time across the four sequences profiled on a single GPU (Table~VI). We time reconstruction from map construction through training, excluding odometry, loop closure, mask generation, and test rendering.

\subsection{Limitations}

Severe errors in the prior LiDAR map can substantially affect the initialization and spatial constraints of Gaussians, map-consistent supervision, and spatiotemporal self-calibration.

\section{Conclusion}

We presented Lightning-GS, a geometry-guided offline LiDAR--camera 3D Gaussian splatting framework that uses a metric LiDAR map as a unified geometric reference throughout reconstruction. By coupling class-specific NDT cell sampling with hard-bounded local reparameterization, Lightning-GS improves surface coverage while preventing photometric updates from pulling primitives off measured surfaces. By verifying semantic masks against static geometry and building occlusion-aware depth targets, it restores valid supervision on misclassified static structures without background depth leakage. Furthermore, its two-stage, gauge-constrained \mbox{spatiotemporal} self-calibration corrects shared extrinsic errors, a global time offset, and zero-mean per-frame residuals, transferring pose corrections to unseen views without test images. Lightning-GS leads the offline comparison in PSNR, SSIM, and LPIPS on all 14 sequences and improves surface coverage on Oxford Spires. Future work will extend Lightning-GS to incremental online reconstruction.
\begin{table}[!t]
\centering
\caption{Lightning-GS Reconstruction Time by Stage (s)}
{\fontsize{8}{9.5}\selectfont\setlength{\tabcolsep}{1pt}\renewcommand{\arraystretch}{1.04}
\begin{tabular*}{\linewidth}{@{\extracolsep{\fill}}lrrrr@{}}
\toprule
Sequence & Preparation & Calibration & Joint training & Total \\
\midrule
CBD & 7.7 & 5.8 & 181.4 & 195.0 \\
Retail & 10.8 & 5.5 & 229.3 & 245.6 \\
Keble & 77.9 & 23.0 & 898.7 & 999.5 \\
VBR Campus & 11.8 & 5.9 & 290.2 & 307.8 \\
\bottomrule
\end{tabular*}}
\par\smallskip\parbox{\linewidth}{\footnotesize Preparation includes map construction, depth target generation, and Gaussian and optional plane initialization.}
\end{table}
\clearpage
{\setlength{\itemsep}{0pt}\setlength{\parskip}{0pt}

\IEEEtriggeratref{23}
}

\end{document}